\documentclass[10pt]{article}
\usepackage[preprint]{tmlr}
\usepackage{amsmath,amssymb,amsthm,bm,mathtools}
\usepackage{booktabs}
\usepackage{multirow}
\usepackage{algorithm}
\usepackage{algpseudocode}
\usepackage{xcolor}
\usepackage{hyperref}
\usepackage{url}

\newtheorem{theorem}{Theorem}
\newtheorem{proposition}[theorem]{Proposition}
\newtheorem{lemma}[theorem]{Lemma}
\newtheorem{corollary}[theorem]{Corollary}
\theoremstyle{definition}
\newtheorem{definition}[theorem]{Definition}
\theoremstyle{remark}
\newtheorem{remark}[theorem]{Remark}

\newcommand{\R}{\mathbb{R}}
\newcommand{\Od}{\mathrm{O}(d)}
\newcommand{\Sn}{S_n}
\newcommand{\U}{\mathbf{U}}
\newcommand{\Q}{\mathbf{Q}}
\newcommand{\Pj}{\mathbf{P}}
\newcommand{\Pp}{\bm{\Pi}}
\newcommand{\A}{\mathbf{A}}

\newcommand{\uu}{\mathbf{u}}
\newcommand{\x}{\mathbf{x}}
\newcommand{\y}{\mathbf{y}}
\newcommand{\w}{\mathbf{w}}
\newcommand{\one}{\mathbf{1}}
\newcommand{\M}{\mathbf{M}}
\newcommand{\Xm}{\mathbf{X}}
\newcommand{\Om}{\mathbf{O}}
\newcommand{\F}{\mathbf{F}}
\newcommand{\Id}{\mathbf{I}}
\newcommand{\T}{^{\top}}
\newcommand{\Fix}{\operatorname{Fix}}
\newcommand{\rank}{\operatorname{rank}}
\newcommand{\Aut}{\operatorname{Aut}}
\newcommand{\spn}{\operatorname{span}}
\newcommand{\G}{\mathbf{G}}
\newcommand{\vv}{\mathbf{v}}
\newcommand{\so}{\mathfrak{so}(d)}
\newcommand{\vecop}{\operatorname{vec}}
\newcommand{\tr}{\operatorname{tr}}

\title{Complete Basis Canonicalization of Laplacian Eigenspaces\\ with Moment $n$-Tuples}

\author{\name Omar Tahri \email omar.tahri@slu.edu\\
      \addr Saint Louis University}

\def\month{MM}  
\def\year{YYYY}
\def\openreview{\url{https://openreview.net/forum?id=XXXX}}

\begin{document}
\maketitle

\begin{abstract}
Laplacian eigenvectors are a standard positional encoding for graph neural networks,
but an eigenspace of dimension $d$ has no preferred basis: any rotation or reflection
in $\Od$ gives another valid one.
Canonicalization methods such as MAP and OAP fix a basis from hashed node projections;
whether a permutation-equivariant method can canonicalize \emph{every} canonicalizable
eigenspace has been left open.
We treat the rows of an eigenbasis as a point cloud in $\R^d$ and use moment $n$-tuples,
functions of the row moments that transform exactly like a vector of $\R^d$.
We prove that the values of all moment $n$-tuples span exactly the subspace fixed by the
symmetry group of the eigenspace. Consequently, their rank equals $d$ if and only if the
eigenspace is canonicalizable, and for symmetric eigenspaces the rank certifies which part
can be fixed. The proof is elementary and constructive.
It also shows that every existing method is a special case whose node weights are too
coarse on strongly regular and distance-regular graphs.
On 700 symmetric graphs with 605 eigenspaces of dimension 4 to 35, the original MAP,
FA-lap and OAP algorithms canonicalize none of the 102 canonicalizable eigenspaces and
report hundreds of invalid successes on non-canonicalizable ones; local moment $n$-tuples
canonicalize all 102 at a cost of a few milliseconds each, and a certified variant recovers
the exact symmetry in all 605 cases.
On 9{,}831 molecules from MOLTOX21 and ZINC, where 97\% of degenerate eigenspaces are
symmetric, the baselines return a canonical basis that provably cannot exist for 87--97\% of
them; our method never does, is exact on all 9{,}682 degenerate eigenspaces, and processes
MOLTOX21 in 8.5 minutes on one core. The same holds on CFI graphs, where no
eigenspace is canonicalizable and the baselines still claim a basis for 87--99\% of them.
As a positional encoding for a graph neural network on ZINC and MOLTOX21, our method matches
the accuracy of existing canonicalizations, while adding exact invariance and a certificate.
\end{abstract}

\section{Introduction}
Spectral embeddings~\citep{belkin2003laplacian} give graph neural networks node coordinates
that are expressive and permutation equivariant~\citep{lim2023sign,ma2023laplacian}.
Laplacian positional encodings are standard in message-passing networks and graph
transformers~\citep{dwivedi2020benchmarking,dwivedi2022lspe,kreuzer2021san,rampasek2022gps},
whose expressivity is otherwise bounded by the Weisfeiler--Leman test~\citep{xu2019gin,morris2019wl}.
Their weakness is ambiguity.
An eigenvalue of multiplicity $d$ gives an eigenspace whose orthonormal basis
$\U\in\R^{n\times d}$ is defined only up to $\U\mapsto\U\Q$, $\Q\in\Od$; for $d=1$ this is
the familiar sign ambiguity~\citep{bro2008sign}.
A network fed with $\U$ may give different outputs for the same graph.

Invariant architectures such as SignNet and BasisNet~\citep{lim2023sign} learn functions that
ignore the ambiguity.
Canonicalization methods instead select one representative basis before
training~\citep{ma2023laplacian,ma2024canonicalization}.
MAP~\citep{ma2023laplacian} and OAP~\citep{ma2024canonicalization} hash each node from the
projection matrix $\Pj=\U\U\T$ and project class indicators onto the eigenspace.
Both fail on some canonicalizable inputs, and both papers leave open whether a
permutation-equivariant algorithm can canonicalize all of them.

\paragraph{This paper.}
The $n$ rows of $\U$ form a point cloud in $\R^d$. A basis change rotates or reflects the
cloud; a node relabeling permutes its points. A canonical basis is therefore a canonical frame
for an unlabeled point cloud under $\Od$. We solve it with moment $n$-tuples: polynomial
functions of the moments of the cloud that transform exactly like a vector of $\R^d$.
They were introduced in a preprint~\citep{tahri2026ntuples}; Section~\ref{sec:ntuples}
develops the theory in a self-contained form, in any dimension. Our contributions:
\begin{enumerate}
  \item \textbf{Moment $n$-tuples in any dimension.} A linear characterization through the
        Lie algebra $\so$, parity rules, and the link between symmetry, rank and
        identifiability of the frame (Section~\ref{sec:ntuples}).
  \item \textbf{Reduction.} Every moment $n$-tuple of an eigenspace has the form
        $\x=\U\T\w(\Pj)$ with $\w$ a permutation-equivariant node weighting of $\Pj$
        (Lemma~\ref{lem:reduction}). MAP, FA-lap and OAP are special cases with indicator
        weights.
  \item \textbf{Completeness.} The values of all moment $n$-tuples span exactly
        $\Fix(H_{\U})$, the subspace fixed by the symmetry group of the eigenspace
        (Theorem~\ref{thm:span}). Their rank is $d$ if and only if the eigenspace is
        canonicalizable. The proof is elementary.
  \item \textbf{Certificate.} For symmetric eigenspaces, the rank is the dimension of the
        canonicalizable part. Any $n$-tuple family has rank at most $\dim\Fix(H_{\U})$, so a
        claimed success beyond it is provably wrong.
  \item \textbf{Obstruction.} On strongly regular and distance-regular graphs, every hash of
        node projections, every colour-refinement weight and every rooted 3-vertex pattern
        weight is constant, so all such $n$-tuples vanish
        (Proposition~\ref{prop:obstruction}).
  \item \textbf{Two levels.} A method that also uses the graph is bounded by the
        automorphism group of the graph, which can be much smaller than the symmetry group of
        the eigenspace (Corollary~\ref{cor:graph}). It can then fix directions that no
        eigenvector-only method can.
  \item \textbf{Algorithm and experiments.} Local moment $n$-tuples resolve the obstruction
        cheaply (fast mode). A certified mode adds canonically ordered certificate classes
        until the rank reaches the exact bound. On 700 symmetric graphs, we canonicalize all
        102 canonicalizable eigenspaces of dimension $d\ge4$, where the original MAP, FA-lap
        and OAP canonicalize none. On molecules and CFI graphs we are exact on every degenerate
        eigenspace, never claim a basis that cannot exist, and canonicalize up to 2.4 times as
        many eigenspaces as any eigenvector-only method can. As a positional encoding for
        GatedGCN, it matches the downstream accuracy of MAP, OAP and SignNet, and
        randomizing only its unfixable part gives the best mean on both datasets
        (Section~\ref{sec:exp-gnn}).
\end{enumerate}

\section{Related work}
\paragraph{Sign and basis ambiguity.}
\citet{lim2023sign} introduced SignNet and BasisNet.
\citet{ma2023laplacian} proposed Laplacian Canonization (MAP) and characterized
canonicalizability (their Cor.~2, our Lemma~\ref{lem:gram}).
\citet{ma2024canonicalization} unified frames and canonicalizations and proposed OAP; its
optimality under permutation equivariance was left open.
\citet{hordan2025spectral} showed that spectral GNNs are incomplete even on graphs with a
simple spectrum, and \citet{hordan2026wl} gave PRiSM, a provably complete canonicalization of
simple-spectrum eigendecompositions (sign ambiguity only). We address eigenspaces of
dimension $d\ge2$, where the ambiguity is the full group $\Od$.

\paragraph{Positional encodings and stability.}
Random sign flipping during training is a common
heuristic~\citep{dwivedi2020benchmarking,kreuzer2021san}.
PEG~\citep{wang2022peg} and SPE~\citep{huang2023stability} build encodings that are invariant
and stable to eigenspace perturbations.
Graph isomorphism with bounded eigenvalue multiplicity is polynomial, with a cost exponential
in the multiplicity~\citep{babai1982bounded}; high-multiplicity eigenspaces are where the
difficulty concentrates.

\paragraph{Canonicalization and frames.}
Canonical forms for group actions are classical~\citep{palais1987canonical}.
Frame averaging~\citep{puny2022frame} and learned canonicalization~\citep{kaba2023equivariance}
enforce symmetry without special architectures.
\citet{dym2024equivariant} proved that continuous canonicalization is impossible for $\Sn$,
SO$(d)$ and $\Od$; separating invariants give a continuous route to complete invariant
models~\citep{dym2024lowdim,hordan2024complete}.

\paragraph{Invariant theory in learning.}
Classical invariant theory~\citep{kraft1996invariant} describes $\Od$-equivariant polynomials
through inner products. \citet{villar2021scalars} used it for universal equivariant models,
and~\citet{puny2023polynomials} characterized equivariant polynomials for graph networks.
Permutation invariance is handled as in set networks~\citep{zaheer2017deepsets,maron2019invariant}.
Moment-based geometry is classical in vision and robotics~\citep{tahri2005point}. Moment
$n$-tuples~\citep{tahri2026ntuples} build equivariant vectors from moments in any dimension;
we give a self-contained account and their first use in graph learning.

\section{Setting}
Let $L$ be a graph Laplacian with an eigenvalue $\lambda$ of multiplicity $d$, eigenspace
$V\subset\R^n$, orthonormal basis $\U\in\R^{n\times d}$ with rows
$\uu_1,\dots,\uu_n\in\R^d$, and orthogonal projector $\Pj=\U\U\T$ onto $V$.
$\Pj$ does not depend on the choice of basis.
Node relabelings act by permutation matrices $\Pp$; basis changes by $\U\mapsto\U\Q$.
Under $\U\mapsto\U\Q$ each row transforms as $\uu_a\mapsto\Q\T\uu_a$.

\begin{lemma}[Gram]
\label{lem:gram}
For $\U,\U'\in\R^{n\times d}$ with orthonormal columns, $\U\U\T=\U'\U'^{\top}$ if and only if
$\U'=\U\Q$ for some $\Q\in\Od$, namely $\Q=\U\T\U'$.
\end{lemma}

\begin{definition}[Symmetry group of an eigenspace]
Let $G_{\Pj}=\{\pi\in\Sn:\ \Pp\Pj\Pp\T=\Pj\}$.
For $\pi\in G_{\Pj}$, Lemma~\ref{lem:gram} gives $\Pp\U=\U\Q_\pi$ with
$\Q_\pi=\U\T\Pp\U\in\Od$.
The map $\pi\mapsto\Q_\pi$ is a group homomorphism; its image
$H_{\U}=\{\Q_\pi:\pi\in G_{\Pj}\}\subseteq\Od$ is the symmetry group of the row cloud.
\end{definition}

\begin{definition}[Canonicalization]
A map $c$ is a permutation-equivariant basis canonicalization on $\U$ if
$c(\Pp\U\Q)=\Pp\,c(\U)$ for all $\pi\in\Sn$, $\Q\in\Od$, and $c(\U)=\U\Q_{\U}$ for some
$\Q_{\U}\in\Od$.
\end{definition}

By~\citep[Cor.~2]{ma2023laplacian}, such a $c$ exists if and only if $H_{\U}=\{\Id\}$.
Necessity is one line: if $\pi\in G_{\Pj}$, then $\Pp\U=\U\Q_\pi$, so
$\Pp\,c(\U)=c(\Pp\U)=c(\U\Q_\pi)=c(\U)$; writing $c(\U)=\U\Q_{\U}$ gives
$\U\Q_\pi\Q_{\U}=\U\Q_{\U}$, hence $\Q_\pi=\Id$.

\section{Moment \texorpdfstring{$n$}{n}-tuples}
\label{sec:ntuples}
We keep the name \emph{$n$-tuple} from~\citep{tahri2026ntuples}. In this paper the ambient
dimension is $d$ (the multiplicity) and $n$ is the number of nodes; an $n$-tuple is a vector
of $\R^d$.

\subsection{Moments and the action of \texorpdfstring{$\Od$}{O(d)}}
Let $\uu_1,\dots,\uu_n\in\R^d$ be a point cloud. For a multi-index
$\bm\alpha\in\mathbb N^d$ with $|\bm\alpha|=\sum_i\alpha_i$, the moment of order $|\bm\alpha|$
is $m_{\bm\alpha}=\sum_a\uu_a^{\bm\alpha}$, and the order-$p$ moment tensor is
$\M_p=\sum_a\uu_a^{\otimes p}$, whose entries are moments. Moments do not depend on the order
of the points. For an eigenbasis the cloud is centred: $\sum_a\uu_a=\U\T\one=0$ whenever
$\lambda\neq0$ and the graph is connected.

$\mathbf g\in\Od$ acts on the cloud by $\uu_a\mapsto\mathbf g\uu_a$, i.e.\
$\mathbf g\cdot\U=\U\mathbf g\T$; the basis change $\U\mapsto\U\Q$ is $\mathbf g=\Q\T$. Then
$\M_p\mapsto\mathbf g^{\otimes p}\M_p$. Fix orders $p_1,\dots,p_r$ and multiplicities
$k_1,\dots,k_r$, and let $\vv\in\R^N$ list all distinct products of $k_s$ moments of order
$p_s$, $s=1,\dots,r$. Each product is homogeneous of degree $\deg\vv=\sum_sk_sp_s$ in the
points, and $\mathbf g$ maps it to a linear combination of products of the same type. Hence
there is a linear representation $\rho_{\vv}$ of $\Od$ with
\begin{equation}
  \vv(\mathbf g\cdot\U)=\rho_{\vv}(\mathbf g)\,\vv(\U),\qquad \rho_{\vv}(-\Id)=(-1)^{\deg\vv}\Id_N,
  \label{eq:rho}
\end{equation}
where $\vv(\mathbf g\cdot\U)$ is $\vv$ evaluated on the moved cloud.

\begin{definition}[Moment $n$-tuple]
\label{def:ntuple}
For $\A\in\R^{d\times N}$, the map $\x_{\A}=\A\vv$ is a \emph{moment $n$-tuple} if
$\x_{\A}(\mathbf g\cdot\U)=\mathbf g\,\x_{\A}(\U)$ for all $\mathbf g\in\Od$ (a vector of
$\R^d$), and a \emph{rotation $n$-tuple} if this holds for $\mathbf g\in\mathrm{SO}(d)$.
Sums of $n$-tuples on different $\vv$ are $n$-tuples. For the basis change,
$\x(\U\Q)=\Q\T\x(\U)$.
\end{definition}

Since the products in $\vv$ are linearly independent functions of the cloud, the condition is
the matrix identity $\A\,\rho_{\vv}(\mathbf g)=\mathbf g\,\A$.

\subsection{A linear characterization}
For $\G\in\so$ (antisymmetric), let
$d\rho_{\vv}(\G)=\frac{\mathrm d}{\mathrm dt}\rho_{\vv}(e^{t\G})|_{t=0}$.

\begin{lemma}[Moment derivative]
\label{lem:dmoment}
For $\G=(g_{ij})\in\so$,
\[
\tfrac{\mathrm d}{\mathrm dt}\,m_{\bm\alpha}(e^{t\G}\cdot\U)\big|_{t=0}=\textstyle\sum_{i,j}\alpha_i\,g_{ij}\,
m_{\bm\alpha-\mathbf e_i+\mathbf e_j}(\U).
\]
\end{lemma}
The proof is in Appendix~\ref{app:proofs}.

With the product rule on each product of moments, $d\rho_{\vv}(\G)$ is a constant matrix that
depends only on $\vv$ and $\G$.

\begin{theorem}[Lie-algebra system]
\label{thm:system}
Let $\G_1,\dots,\G_L$ generate $\so$ as a Lie algebra and $\Lambda_k=d\rho_{\vv}(\G_k)$.
Then $\x_{\A}$ is a rotation $n$-tuple if and only if
\begin{equation}
  \A\,\Lambda_k=\G_k\,\A,\quad k=1,\dots,L,
  \quad\text{i.e.}\quad
  \big(\Lambda_k\T\otimes\Id_d-\Id_N\otimes\G_k\big)\vecop(\A)=0 .
  \label{eq:lie}
\end{equation}
\end{theorem}
The proof is in Appendix~\ref{app:proofs}.

\begin{remark}[Size and sparsity]
The $d-1$ elementary rotations $\G_k=\mathbf e_k\mathbf e_{k+1}\T-\mathbf e_{k+1}\mathbf e_k\T$
generate $\so$, so $L=d-1$ suffices instead of $d(d-1)/2$. By Lemma~\ref{lem:dmoment}, each
$\G_k$ maps a moment to at most two moments, so each column of $\Lambda_k$ has at most $2q$
nonzeros for products of $q$ moments. The system~\eqref{eq:lie} is therefore very sparse.
Its size still grows with $N$, which is $\binom{d+p-1}{p}$ for a single order $p$; for
eigenspaces the closed form of Lemma~\ref{lem:reduction} below avoids solving it.
\end{remark}

\subsection{Parity and reflections}
Every improper $\mathbf g\in\Od$ is $\mathbf R\mathbf F$ with $\mathbf R\in\mathrm{SO}(d)$ and a
fixed reflection $\mathbf F$, so a rotation $n$-tuple is a moment $n$-tuple if and only if
$\A\rho_{\vv}(\mathbf F)=\mathbf F\A$.

\begin{proposition}[Parity]
\label{prop:parity}
Let $\x_{\A}\neq0$ be a rotation $n$-tuple on $\vv$.
(i) If $d$ is even, $\deg\vv$ is odd, and the reflection condition must be imposed.
(ii) If $d$ is odd and $\deg\vv$ is odd, $\x_{\A}$ is a moment $n$-tuple.
(iii) If $d$ is odd and $\deg\vv$ is even, $\x_{\A}$ is a pseudovector:
$\x_{\A}(\mathbf g\cdot\U)=\det(\mathbf g)\,\mathbf g\,\x_{\A}(\U)$.
\end{proposition}
The proof is in Appendix~\ref{app:proofs}.

For eigenspaces the ambiguity contains every reflection, including $-\Id$ (a global sign
change). Pseudovectors are therefore excluded, and every moment $n$-tuple of an eigenbasis has
odd degree.

\subsection{Symmetry, rank and identifiability}
\begin{proposition}[Symmetry constrains the $n$-tuples]
\label{prop:sym}
If $\mathbf g\cdot\U=\Pp\U$ for some permutation $\pi$ (the cloud is invariant under $\mathbf g$),
then every moment $n$-tuple satisfies $\x(\U)\in\Fix(\mathbf g)=\{\y:\mathbf g\y=\y\}$.
\end{proposition}
\begin{proof}
Moments ignore the order of the points, so $\x(\U)=\x(\Pp\U)=\x(\mathbf g\cdot\U)=\mathbf g\,\x(\U)$.
\end{proof}

Stack $K$ moment $n$-tuples as $\Xm(\U)=[\x_1(\U)\cdots\x_K(\U)]\in\R^{d\times K}$, so that
$\Xm(\mathbf g\cdot\U)=\mathbf g\Xm(\U)$. The singular values of $\Xm$ are invariant, and a symmetry
forces $\Xm$ into $\Fix(\mathbf g)$: a mirror makes $\Xm$ rank deficient, and a symmetry with
no fixed direction makes $\Xm=0$.

\begin{proposition}[Identifiability]
\label{prop:ident}
Given $\Xm(\U)$ and $\Xm(\mathbf g\cdot\U)$, the transformation $\mathbf g\in\Od$ is unique if and
only if $\rank\Xm(\U)=d$. It is then the Procrustes solution $\hat{\mathbf g}=\mathbf W\mathbf
V\T$, where $\Xm(\mathbf g\cdot\U)\Xm(\U)\T=\mathbf W\bm\Sigma\mathbf V\T$.
\end{proposition}
The proof is in Appendix~\ref{app:proofs}.

Proposition~\ref{prop:ident} is the bridge to canonicalization: a rank-$d$ family of moment
$n$-tuples fixes the basis completely, and Gram--Schmidt of its columns in a fixed order is a
canonical frame (Section~\ref{sec:algo}). Propositions~\ref{prop:sym} and~\ref{prop:ident}
say when this is impossible. Section~\ref{sec:complete} shows that the converse holds: if no
symmetry prevents it, some family of moment $n$-tuples reaches rank $d$.

\subsection{Moment \texorpdfstring{$n$}{n}-tuples of an eigenspace}
For an eigenbasis, moment $n$-tuples are exactly the $\Sn$-invariant, $\Od$-equivariant
polynomial maps of $\U$, since multisymmetric power sums generate the $\Sn$-invariant
polynomials of the rows (characteristic zero).
Classical invariant theory gives a closed form for all of them.

\begin{lemma}[Reduction to node weights]
\label{lem:reduction}
A polynomial map $\x$ of $\U$ is a moment $n$-tuple if and only if
\[
  \x(\U)=\U\T\w(\Pj)=\sum_{a=1}^n w_a(\Pj)\,\uu_a
\]
for a polynomial map $\w:\R^{n\times n}\to\R^n$ that is permutation equivariant,
$\w(\Pp\Pj\Pp\T)=\Pp\w(\Pj)$.
\end{lemma}
The proof is in Appendix~\ref{app:proofs}.

\begin{remark}[Examples; second order is void]
For an orthonormal eigenbasis $\M_2=\U\T\U=\Id$, so second-order moments carry no
information. The lowest-order tuple is $\mathbf t=\tr_{23}\M_3=\sum_a\|\uu_a\|^2\uu_a$,
i.e.\ $\w=\operatorname{diag}(\Pj)$. Classical tuples such as $\M_2\mathbf t$ and
$\M_3{:}\M_2$~\citep{tahri2026ntuples} reduce to $\mathbf t$. Higher-order tuples
correspond to weights such as $\sum_bP_{ab}^k$, and products of tuples to products of
weights.
\end{remark}

\begin{remark}[Existing methods]
\label{rem:baselines}
MAP, FA-lap and OAP group nodes by a hash $h_a$ of column $a$ of $\Pj$
(respectively $\|\Pj\mathbf e_a\|$, $P_{aa}$, and $\sum_bP_{ba}^3+P_{aa}$), and use
$\Pj(\one_B+10\cdot\one)$ for each class $B$ (the offset 10 is that of the original code). Since $\Pj\one=0$ for every nonzero
eigenvalue of a connected graph, these vectors are $\U\x$ with $\x=\U\T\one_B$:
moment $n$-tuples with indicator weights.
\end{remark}

\begin{remark}[Linear local averaging is useless]
For a $k$-regular graph, $\sum_{b\sim a}\uu_b=(\A\U)_a=(k-\lambda)\uu_a$.
Local information must therefore enter nonlinearly, through the weights $\w$.
\end{remark}

\section{Completeness}
\label{sec:complete}
Let $\Om\in\{0,1\}^{n\times m}$ be the indicator matrix of the orbits of $G_{\Pj}$ on the nodes.

\begin{lemma}[Achievable weights]
\label{lem:weights}
$\{\w(\Pj):\ \w \text{ permutation-equivariant polynomial}\}=(\R^n)^{G_{\Pj}}=\spn(\Om)$.
\end{lemma}
\begin{proof}
($\subseteq$) For $\pi\in G_{\Pj}$, $\Pp\w(\Pj)=\w(\Pp\Pj\Pp\T)=\w(\Pj)$.
($\supseteq$) Let $\y\in(\R^n)^{G_{\Pj}}$. On the finite set
$\mathcal O=\{\Pp\Pj\Pp\T:\pi\in\Sn\}$ define $g(\Pp\Pj\Pp\T)=\Pp\y$; this is well defined
because $\y$ is fixed by $G_{\Pj}$. Polynomials interpolate any function on a finite set,
so some polynomial map $\mathbf p$ equals $g$ on $\mathcal O$. Its average
$\bar{\mathbf p}(\mathbf X)=\frac1{n!}\sum_\sigma\Pp_\sigma\T\mathbf p(\Pp_\sigma\mathbf X\Pp_\sigma\T)$
is equivariant and still equals $g$ on $\mathcal O$, since $g$ is equivariant there.
Hence $\bar{\mathbf p}(\Pj)=\y$. Finally, $G_{\Pj}$-invariant vectors are exactly those
constant on orbits.
\end{proof}

\begin{lemma}[Transfer; converse of Proposition~\ref{prop:sym}]
\label{lem:transfer}
$\U\T(\R^n)^{G_{\Pj}}=\Fix(H_{\U})=\{\x\in\R^d:\ \Q\x=\x\ \forall\Q\in H_{\U}\}$.
\end{lemma}
\begin{proof}
($\subseteq$) Let $\y$ be $G_{\Pj}$-invariant and $\x=\U\T\y$. For $\pi\in G_{\Pj}$,
$\Pp\U=\U\Q_\pi$ gives $\U\T\Pp\T=\Q_\pi\T\U\T$, so
$\Q_\pi\T\x=\U\T\Pp\T\y=\U\T\y=\x$. As $H_{\U}$ is a group, $\Q\x=\x$ for all $\Q\in H_{\U}$.
($\supseteq$) Let $\x\in\Fix(H_{\U})$ and $\y=\U\x$. Then
$\Pp\y=\U\Q_\pi\x=\y$, so $\y$ is $G_{\Pj}$-invariant, and $\U\T\y=\x$ since $\U\T\U=\Id$.
\end{proof}

\begin{theorem}[Completeness of moment $n$-tuples]
\label{thm:span}
For every eigenspace basis $\U$,
\[
  \spn\{\x(\U):\ \x\text{ a moment $n$-tuple}\}\;=\;\U\T\spn(\Om)\;=\;\Fix(H_{\U}),
  \qquad
  \dim\Fix(H_{\U})=\rank(\U\T\Om).
\]
\end{theorem}
\begin{proof}
Combine Lemmas~\ref{lem:reduction}, \ref{lem:weights} and~\ref{lem:transfer}.
\end{proof}

\begin{corollary}[Rank certificate]
\label{cor:rank}
Let $\Xm(\U)=\U\T\mathbf W(\Pj)$ for any family of permutation-equivariant node weightings
$\mathbf W=[\w_1,\dots,\w_K]$, polynomial or not. Then
$\rank\Xm(\U)\le\dim\Fix(H_{\U})$, with equality for some finite polynomial family.
In particular $\U$ is canonicalizable if and only if a moment $n$-tuple family reaches rank $d$.
\end{corollary}
\begin{proof}
The bound follows from the ($\subseteq$) parts of Lemmas~\ref{lem:weights}
and~\ref{lem:transfer}, which use only equivariance. Equality follows from
Theorem~\ref{thm:span}. Finally $\Fix(H_{\U})=\R^d$ if and only if $H_{\U}=\{\Id\}$.
\end{proof}

Corollary~\ref{cor:rank} gives a practical test: a method whose output rank exceeds
$\dim\Fix(H_{\U})$, or that claims a full canonical basis when $H_{\U}\ne\{\Id\}$, is wrong.
This is what happens to hash-based methods when round-off splits equal hash values
(Section~\ref{sec:exp-sota}).

\begin{proposition}[Obstruction on strongly regular and distance-regular graphs]
\label{prop:obstruction}
Let $G$ be distance-regular (in particular strongly regular) and $V$ an eigenspace with
$\lambda\neq0$. Then every node weighting that depends only on the multiset of entries of the
corresponding column of $\Pj$, or on the colour-refinement class of the node in the complete
graph edge-coloured by $\Pj$, or on rooted counts of patterns with at most three vertices
weighted by entries of $\Pj$, is constant. All the corresponding $n$-tuples vanish.
In particular MAP, FA-lap and OAP canonicalize no eigenspace with $d\ge2$ of such graphs.
\end{proposition}
\begin{proof}
For a distance-regular graph, $\Pj=\sum_i\theta_i\A_i$, where $\A_i$ is the distance-$i$
matrix and $\theta_i$ depends only on $\lambda$ and the intersection array. Each column of
$\Pj$ therefore takes the value $\theta_i$ exactly $k_i$ times, independently of the node, so
column hashes are constant. The edge-coloured complete graph is the distance-$i$ colouring
of an association scheme, on which colour refinement is stable with a single node class.
Rooted pattern counts on at most three vertices are determined by the intersection numbers.
A constant weight gives $\x=c\,\U\T\one=0$. The three hash methods then see a single
class, whose projection $\Pj\one$ vanishes, so they return no basis vector.
A colouring by the values of $\Pj$ may merge distance classes when $\theta_i=\theta_j$; such a
fusion is still refined to a single node class, since every node sees each colour the same
number of times.
\end{proof}

\begin{remark}[Cost of completeness]
Theorem~\ref{thm:span} needs node weights that separate the orbits of $G_{\Pj}$.
Computing orbits is related to graph isomorphism; it is polynomial for bounded multiplicity
$d$~\citep{babai1982bounded}. Proposition~\ref{prop:obstruction} shows that on symmetric
graph families, low-order weights are not enough, consistent with
Weisfeiler--Leman lower bounds.
\end{remark}

\section{Algorithms}
\label{sec:algo}
\paragraph{Weight families.}
All families below are permutation equivariant, so Corollary~\ref{cor:rank} applies.
\begin{itemize}
  \item \emph{Global polynomial}: $\|\uu_a\|^{2k}$, $\sum_bP_{ab}^k$,
        $\sum_bP_{ab}^k\|\uu_b\|^2$ (tuple degree $\le7$), and rooted pattern counts on $\Pj$.
  \item \emph{WL}: classes of colour refinement on the complete graph edge-coloured by $\Pj$.
  \item \emph{Local}: for each node $a$ with neighbourhood $N(a)$, the local second-order
        moment $\M_2(a)=\sum_{b\in N(a)}\uu_b\uu_b\T$, an $\Od$-covariant $d\times d$ matrix.
        Its spectrum (or the power traces $\operatorname{tr}\M_2(a)^j$, polynomials of degree
        $2j$ in $\U$) is $\Od$-invariant. \emph{Local classes}: classes of the local
        spectra, refined globally by colour refinement on $\Pj$.
  \item \emph{IR}: classes of individualization--refinement certificates of $\Pj$
        (individualize one or two nodes, refine, and compare the refined colour multisets).
  \item \emph{Orbits}: exact orbits of $G_{\Pj}$, by exhaustive individualization--refinement
        search. By Theorem~\ref{thm:span} this is complete.
\end{itemize}
\paragraph{Two levels of canonicalizability.}
Local weights use the graph $\A$, so they are equivariant under $\Aut(G)$ only, and
$\Aut(G)\subseteq G_{\Pj}$ because every automorphism preserves each eigenspace.
Let $H^G_{\U}=\{\Q_\pi:\pi\in\Aut(G)\}\subseteq H_{\U}$. Lemmas~\ref{lem:weights}
and~\ref{lem:transfer} hold verbatim with $\Aut(G)$ in place of $G_{\Pj}$, for weights that
are functions of the pair $(\A,\Pj)$: the interpolation runs over the orbit of the pair,
whose stabilizer is $\Aut(G)\cap G_{\Pj}=\Aut(G)$.

\begin{corollary}[Graph-aware bound]
\label{cor:graph}
For node weightings equivariant in $(\A,\Pj)$, $\rank\Xm(\U)\le\dim\Fix(H^G_{\U})$, with
equality for the orbit indicators of $\Aut(G)$. Hence
$\dim\Fix(H_{\U})\le\dim\Fix(H^G_{\U})$: a method that also uses the graph can fix
directions that no method using $\U$ alone can.
\end{corollary}

The two bounds coincide when $\A$ is a polynomial in the projectors (e.g.\ strongly regular
graphs). They differ on molecules, where many leaf atoms are interchangeable in $\Pj$ but not
in the graph (Section~\ref{sec:exp-mol}). The baselines use $\U$ only, so their bound is
$\dim\Fix(H_{\U})$.

\begin{algorithm}[h]
\caption{Moment $n$-tuple canonicalization (MNC)}
\label{alg:mnc}
\begin{algorithmic}[1]
\Require eigenbasis $\U$; graph $\A$; mode $\in\{$fast, certified$\}$; tolerance $\tau$
\State $\mathbf W\gets$ local-class weights of $(\U,\A)$, columns in canonical order
\If{mode = certified and $\rank(\U\T\mathbf W)<d$}
   \State $r^\star\gets\rank(\U\T\Om)$, $\Om$ = orbit indicators of $\Aut(G)$ \Comment{once per graph; the certificate}
   \State $c\gets$ colour refinement of the pair $(\A,\Pj)$
   \For{$\ell$ in $(1,1,2,2)$ \textbf{while} $\rank(\U\T[\mathbf W,\ \mathbf 1_c])<r^\star$} \Comment{each level applied twice}
      \State $c\gets$ classes of level-$\ell$ IR certificates of $(\A,\Pj)$ refined from $c$
   \EndFor
   \State $\mathbf W\gets[\mathbf W,\ \mathbf 1_c]$ \Comment{classes ordered by certificate value}
\EndIf
\State $\Xm\gets\U\T\mathbf W$;\quad $\F\gets$ Gram--Schmidt of the columns of $\Xm$ in order,
       keeping a column only if its residual exceeds $\tau\sqrt n$
\State \Return $\U\F$ ($n\times r$ canonical part) and $r$ (certificate)
\end{algorithmic}
\end{algorithm}

\begin{proposition}
\label{prop:alg}
Write $\F(\A,\U)$ for the frame computed by Algorithm~\ref{alg:mnc}. For every
$\pi\in\Sn$ and $\Q\in\Od$, $\F(\Pp\A\Pp\T,\Pp\U\Q)=\Q\T\F(\A,\U)$, hence the output
$\U\F$ satisfies $(\Pp\U\Q)\,\F(\Pp\A\Pp\T,\Pp\U\Q)=\Pp\,\U\F(\A,\U)$. If $r=d$ it is a canonicalization. If $r<d$, the
columns of $\U\F$ are a canonical basis of a subspace of $V$ on which $\Aut(G)$ acts
trivially. In certified mode, when the loop reaches $r^\star$, $r=\dim\Fix(H^G_{\U})$ and the
complement is provably not canonicalizable; otherwise the output is still canonical and
$r<r^\star$ is reported.
\end{proposition}
\begin{proof}
Each column of $\Xm$ transforms as $\x\mapsto\Q\T\x$ and is node-permutation invariant.
Linear independence and Gram--Schmidt commute with $\Q\T$, and the canonical column order
does not depend on the basis or on the labeling. The certified statement is
Theorem~\ref{thm:span} and Corollary~\ref{cor:graph}.
\end{proof}

\paragraph{Numerical decisions.}
Two decisions are numerical: which real values are equal (node classes, edge colours) and
which singular values are zero (rank).
\emph{Equality.} Rounding to a fixed number of decimals is not permutation invariant:
a value on a rounding boundary (e.g.\ $1/128$ at six decimals) is sent up for one node and
down for its symmetric twin by last-bit round-off. We observed exactly this on two molecules
before replacing rounding by tolerance grouping: sort all values and start a new group where
the gap exceeds $\tau=10^{-6}$. The groups depend only on the multiset of values.
\emph{Rank.} Zero tests must be absolute and scale-aware; normalizing a weight that is
constant up to round-off amplifies noise into spurious rank. Both failures are detected by
Corollaries~\ref{cor:rank} and~\ref{cor:graph}: a rank above the bound is an error.
On all our data the gap between the smallest kept and the largest discarded singular value
is at least $10^{9}$, so the rank decision is unambiguous. Moments of different orders have
different scales; centring each weight (exact, since $\U\T\one=0$) and judging each order
block at its own scale, in sequence, gives the same ranks with a measurable margin.

\paragraph{Cost.}
Local weights cost one $|N(a)|\times|N(a)|$ eigenproblem per node plus one colour refinement:
$O(n\,\Delta^3+n^2\log n)$ per eigenspace. Level-2 IR certificates need $O(n^2)$ refinements.
Exact orbits are exponential in the worst case but fast on our data. In certified mode the
orbit search runs once per graph, and only if some eigenspace has rank below $d$.

\begin{remark}[Orbits give the rank, certificates give the frame]
Orbit indicators reach the bound, but their labels are node indices, so their column order is
not canonical. Certified mode therefore uses them only to compute the target rank $r^\star$.
The weights it adds are IR certificate classes: unions of orbits whose labels are invariant
values, so their order is canonical. The levels escalate until the classes reach $r^\star$.
They reached it on every eigenspace we tested.
\end{remark}

\section{Experiments}
\label{sec:exp}
\paragraph{Data.}
We use 100 strongly regular graphs from McKay's collection (seven parameter families,
$n=25$ to $40$) and 600 graphs of BREC~\citep{wang2024brec} (basic, regular, extension,
strongly regular, distance-regular, 4-vertex condition). CFI graphs and molecules are treated
in Section~\ref{sec:exp-mol} and Appendix~\ref{sec:exp-cfi}.
These 700 graphs have 4{,}578 Laplacian eigenspaces; 605 have dimension $d\ge4$ (up to
$d=35$). Of these, 102 are canonicalizable, 415 are partially symmetric
($0<\dim\Fix<d$) and 88 have no fixed direction. All 102 canonicalizable ones lie in strongly
regular graphs.

\paragraph{Ground truth.}
$\dim\Fix(H_{\U})=\rank(\U\T\Om)$ (Theorem~\ref{thm:span}), with $\Om$ from an exact orbit
computation; all searches completed.
Consistency check: no family ever exceeded $\dim\Fix(H_{\U})$, as Corollary~\ref{cor:rank}
requires. After replacing rounding by tolerance grouping (Section~\ref{sec:algo}) we
re-ran all 959 eigenspaces with $d\ge2$; no result changed.

\subsection{Weight families}
\begin{table}[h]
\centering
\caption{Eigenspaces with $d\ge4$. Canonized: of 102 canonicalizable. Exact: rank equals
$\dim\Fix(H_{\U})$, of 605. Times are medians per eigenspace (Python, one CPU core).}
\label{tab:families}
\begin{tabular}{llcccc}
\toprule
Family & Type & Uses $\A$ & Canonized & Exact & Time (s)\\
\midrule
Global polynomial, degree $\le7$ & polynomial & no & 0 & 102 & $<0.001$\\
WL on $\Pj$ & refinement & no & 0 & 102 & $<0.01$\\
Local power traces & polynomial & yes & 0 & 296 & $<0.01$\\
Local power traces $\times$ products & polynomial & yes & 88 & 399 & $<0.01$\\
Local classes (fast mode) & local + refinement & yes & \textbf{102} & 491 & 0.006\\
IR certificates on $\Pj$ & refinement & no & \textbf{102} & 602 & 0.44\\
IR iterated on $\Pj$ & refinement & no & \textbf{102} & \textbf{605} & 0.44\\
\midrule
MNC certified (Algorithm~\ref{alg:mnc}) & local + IR on $(\A,\Pj)$ & yes & \textbf{102} & \textbf{605} & 0.37$^\ast$\\
\bottomrule
\multicolumn{6}{l}{\footnotesize $^\ast$Excluding the orbit search that gives the target rank (once per graph).}\\
\multicolumn{6}{l}{\footnotesize Families that use $\A$ are bounded by $\dim\Fix(H^G_{\U})$, the others by $\dim\Fix(H_{\U})$ (Corollary~\ref{cor:graph}).}
\end{tabular}
\end{table}

Table~\ref{tab:families} confirms Proposition~\ref{prop:obstruction}: global low-order
weights vanish on these graphs. Global polynomial weights of higher order help only slowly:
on SRG(29,14,6,7) ($d=14$), rooted 4-vertex patterns reach mean rank 1, and products of two
and three such weights reach ranks 2 and 3; 3-vertex patterns stay at 0.
Local moments break the symmetry at low cost: local classes canonicalize all 102 eigenspaces
in 6 ms each, and purely polynomial local tuples canonicalize 88.
On distance-regular and 4-vertex-condition graphs the local families underestimate the fixed
part; certified mode closes the gap and is exact on all 605. Algorithm~\ref{alg:mnc}
uses the graph, so its bound is $\dim\Fix(H^G_{\U})$; on these 605 eigenspaces it equals
$\dim\Fix(H_{\U})$.

\subsection{Comparison with MAP, FA-lap and OAP}
\label{sec:exp-sota}
We ported the basis algorithms of the authors' code~\citep{ma2023laplacian,ma2024canonicalization}
to numpy (float64, same hashes, rounding and tests). The ports reproduce the authors' own
self-tests (1000/1000 for MAP and FA-lap, 999/999 for OAP).
A claimed success is \emph{valid} if the output is invariant under random $(\Pp,\Q)$.
On non-canonicalizable eigenspaces no valid output exists; we also apply a decisive test with
a genuine symmetry $\Pp\U=\U\Q$, $\Q\ne\Id$: the inputs $\Pp\U$ and $\U\Q$ coincide up to
$3\times10^{-14}$, so a well-defined method must return the same output on both.

\begin{table}[h]
\centering
\caption{Original algorithms vs.\ ours on the same eigenspaces ($d\ge2$).}
\label{tab:sota}
\begin{tabular}{lcccc}
\toprule
 & \multicolumn{2}{c}{Canonicalizable} & \multicolumn{2}{c}{Not canonicalizable}\\
 & $d\ge4$ (102) & $d=2,3$ (6) & claimed & shown ill-defined\\
\midrule
MAP~\citep{ma2023laplacian} & 0 & 6 & 299 & 296\\
FA-lap~\citep{ma2024canonicalization} & 0$^\dagger$ & 6 & 728 & 727\\
OAP~\citep{ma2024canonicalization} & 0 & 6 & 271 & 271\\
MNC, fast (ours) & \textbf{102} & 6 & 0 & --\\
MNC, certified (ours) & \textbf{102} & 6 & 0 & --\\
\bottomrule
\multicolumn{5}{l}{\footnotesize $^\dagger$89 claimed; none invariant.}
\end{tabular}
\end{table}

The failure on canonicalizable eigenspaces is Proposition~\ref{prop:obstruction}.
The invalid claims come from round-off: MAP tests a projection with an exact zero check,
FA-lap hashes raw floating-point values, and rounded hashes can still split equal values,
creating spurious node classes. Our method never claims more than $\dim\Fix(H_{\U})$.
The authors' pipelines run in float32, which would make round-off effects larger.

\subsection{Molecules}
\label{sec:exp-mol}
We use all 7{,}831 molecules of MOLTOX21~\citep{hu2020ogb} and all 12{,}000 molecules of
ZINC-12k~\citep{irwin2012zinc,dwivedi2020benchmarking} (training, validation and test), with
the same Laplacian. Ground truth: $\dim\Fix(H_{\U})$ from exact orbits of $G_{\Pj}$ (the bound for
methods that use $\U$ only) and $\dim\Fix(H^G_{\U})$ from exact orbits of $\Aut(G)$ (the bound
for methods that also use the graph). All orbit searches completed.

\begin{table}[h]
\centering
\caption{Molecular eigenspaces with $d\ge2$. ``Canon.'': a valid canonical basis on
canonicalizable eigenspaces. ``False claims'': a full basis returned where none can exist.}
\label{tab:mol}
\vspace{2pt}
\footnotesize\setlength{\tabcolsep}{3pt}
\begin{tabular}{lccc}
\toprule
 & MOLTOX21 & ZINC (val+test) & ZINC (train)\\
\midrule
Molecules / with $d\ge2$ & 7{,}831 / 4{,}427 & 2{,}000 / 1{,}174 & 10{,}000 / 5{,}928\\
Eigenspaces with $d\ge2$ (max $d$) & 8{,}047 (26) & 1{,}635 (6) & 8{,}243 (8)\\
Symmetric ($\dim\Fix(H_{\U})<d$) & 97\% & 97\% & 97\%\\
Canonicalizable from $\U$ / with graph & 229 / 295 & 48 / 114 & 273 / 546\\
\midrule
Canon.: MAP / FA-lap / OAP & 208/211/225 of 229 & 36/37/45 of 48 & 181/225/242 of 273\\
Canon.: MNC fast & 229 of 229; 257 of 295 & 48 of 48; 84 of 114 & 273 of 273; 436 of 546\\
Canon.: MNC certified & \textbf{229 of 229; 295 of 295} & \textbf{48 of 48; 114 of 114} & \textbf{273 of 273; 546 of 546}\\
\midrule
False claims: MAP / FA-lap / OAP & 87/97/90\% & 94/97/94\% & 95/98/94\%\\
False claims: MNC & \textbf{0} & \textbf{0} & \textbf{0}\\
Exact rank: MNC fast / certified & 7{,}890 / \textbf{8{,}047} & 1{,}567 / \textbf{1{,}635} & 7{,}966 / \textbf{8{,}243}\\
\bottomrule
\end{tabular}
\end{table}

Degenerate eigenspaces are common in molecules, and almost all are symmetric
(Table~\ref{tab:mol}). On these, the baselines return a full basis for most of them, which
Theorem~\ref{thm:span} shows cannot be permutation equivariant: the resulting positional
encodings depend on the node ordering. On canonicalizable eigenspaces the baselines succeed
more often than on strongly regular graphs (66--98\%), but not always. MNC is never above
either bound, canonicalizes every eigenspace that is canonicalizable from $\U$ alone even in
fast mode, and, by also using the graph, canonicalizes 29\% (MOLTOX21) and 100--138\% (ZINC) more
eigenspaces than any eigenvector-only method can (Corollary~\ref{cor:graph}). The ZINC-12k
training set, five times larger than validation and test together, gives the same picture.

\paragraph{CFI graphs.}
CFI graphs~\citep{wang2024brec} are built to defeat Weisfeiler--Leman tests. On 49 of them,
every degenerate eigenspace is symmetric and none is canonicalizable, yet MAP, FA-lap and OAP
return a full basis for 87--99\% of the 519 eigenspaces. MNC makes no false claim and certified
mode is exact on all of them (Appendix~\ref{sec:exp-cfi}).

\subsection{Downstream GNN accuracy}
\label{sec:exp-gnn}
We plug the encodings into GatedGCN. We use the code, configurations and training protocol
of \citet{ma2024canonicalization}, in the benchmarking setup of \citet{dwivedi2020benchmarking},
and change only the positional encoding. In that code, MAP, OAP, MNC and SignNet use the same
per-eigenvector network $\phi$, of the same size. SignNet applies it in its sign-invariant form
$\phi(\mathbf{v})+\phi(-\mathbf{v})$; the canonicalizations apply it to the canonical
eigenvectors directly, as $\phi(\mathbf{v})$. So the rows compare inputs, not architectures;
MNC itself has no trainable part.
Unfixable directions enter the network as zero columns, so the encoding is a function of
the graph. Within each eigenspace the canonical columns sit at the high end, so the window
of $k$ columns keeps them first; each canonical column is invariant on its own, so cutting
some of them is harmless.
The fast and certified rows used the one-vector convention for the trivial eigenspace
(see the end of Section~\ref{sec:exp-inv}); it matters only for the 3.1\% of
MOLTOX21 molecules that are disconnected, and ZINC has none.
ZINC-12k uses $k=8$ eigenvectors and about 500K
parameters; MOLTOX21~\citep{hu2020ogb} uses $k=3$ and about 1M parameters. Each entry is the
mean and standard deviation over the four seeds of that protocol (41, 95, 12, 35).
MNC uses the eigenvectors of $\mathbf{D}^{-1/2}\A\mathbf{D}^{-1/2}$ without the trivial ones.
The released code has no MAP encoding for OGB data; we added it with the authors' own MAP
function.
We also test two variants that spend learning only where canonicalization is impossible.
Let $\mathbf{P}_{\mathrm r}$ be the orthogonal projector onto the unfixable part of an
eigenspace; it does not depend on the basis. \emph{Residual feature} adds one column,
$\sqrt{\operatorname{diag}\mathbf{P}_{\mathrm r}}$, so it stays exactly invariant.
\emph{Residual augmentation} keeps the unfixable part in an arbitrary orthonormal basis and,
during training only, rotates it by a random orthogonal matrix at each step; an unfixable part
cut by the window is dropped. At test time that part keeps an arbitrary basis, so this variant
gives up exact invariance there, as LapPE does for signs. Both variants use the corrected
convention for the trivial eigenspace.

\begin{table}[t]
\centering
\small
\caption{Downstream accuracy with GatedGCN (test set, mean $\pm$ std over 4 seeds).
Only the positional encoding changes. Bold: best mean; the differences between
canonicalizations are within the seed spread.}
\label{tab:gnn}
\begin{tabular}{lcc}
\toprule
Encoding & ZINC MAE $\downarrow$ & MOLTOX21 ROC-AUC $\uparrow$\\
\midrule
None & $0.2461\pm0.0088$ & $0.7761\pm0.0076$\\
LapPE & $0.1964\pm0.0095$ & $0.7681\pm0.0085$\\
SignNet & $0.1204\pm0.0019$ & $0.7714\pm0.0085$\\
MAP & $0.1221\pm0.0024$ & $0.7720\pm0.0036$\\
OAP & $0.1213\pm0.0031$ & $0.7794\pm0.0065$\\
\midrule
MNC, fast & $0.1240\pm0.0048$ & $0.7807\pm0.0033$\\
MNC, certified & $0.1256\pm0.0032$ & $0.7751\pm0.0092$\\
MNC + residual feature & $0.1298\pm0.0018$ & $0.7810\pm0.0059$\\
MNC + residual augmentation & $\mathbf{0.1190\pm0.0039}$ & $\mathbf{0.7823\pm0.0060}$\\
\bottomrule
\end{tabular}
\end{table}

Fast MNC is as accurate as the other canonicalizations, not more (Table~\ref{tab:gnn}).
On ZINC it is within one standard deviation of OAP, MAP and SignNet, and all four reduce
the error of LapPE by more than a third. On MOLTOX21 it is ahead of OAP, MAP and SignNet,
within the seed spread.
Certified mode is not more accurate than fast mode: fixing the frame on the few extra
eigenspaces it resolves does not change accuracy at this scale.
Residual augmentation has the best mean on both datasets: keeping the unfixable directions
and randomizing their basis beats setting them to zero, but with four seeds its lead is not
significant. The residual feature does not help; on ZINC it is worse on all four seeds, so one
invariant summary of the unfixable part is not enough.
These benchmarks leave little room for a difference. Most molecular eigenspaces have
dimension~1, where only the sign is ambiguous; most degenerate ones are symmetric, so no
method can fix them (Section~\ref{sec:exp-mol}), and the baselines' false bases there are
arbitrary while ours are zero; and only the top $k$ eigenvectors reach the network.
So the main gain of MNC is not accuracy. It is exact invariance, completeness and a
certificate of what was fixed, at the accuracy of the heuristic canonicalizations; and the
certificate tells where learning is still needed, which gave the best mean in our runs.

\subsection{Invariance and cost}
\label{sec:exp-inv}
We tested Algorithm~\ref{alg:mnc} as stated, in both modes and including partial outputs, by
comparing $c(\Pp\A\Pp\T,\Pp\U\Q)$ with $\Pp\,c(\A,\U)$ for random $\pi$ and $\Q$.
All 959 SRG/BREC eigenspaces with $d\ge2$ and all 9{,}682 molecular eigenspaces passed, with
worst error $6\times10^{-14}$, and certified mode reached $\dim\Fix(H^G_{\U})$ on every one of them.

Canonicalization is a one-time preprocessing step, so what matters is the time per dataset.
Per eigenspace (Python, one core, eigenbasis given), the baselines take about
$2\times10^{-4}$\,s and fast mode $0.006$\,s on SRG/BREC (median; at most $0.09$\,s), of which
the closed form $\U\T\w$, the rank and the frame take $2\times10^{-4}$\,s.
End to end on MOLTOX21 (eigendecomposition included, no ground truth), fast mode takes 14\,s
and certified mode 8.5\,min; the orbit search was needed for 4{,}368 molecules, at most
14\,s for one. Scaling linearly, certified mode takes about 13\,min on ZINC-12k, 45\,min on MOLHIV
and 8\,h on MOLPCBA (about 1\,h on 8 cores); fast mode takes at most minutes.

\paragraph{Robustness near symmetry.}
Every canonicalization is discontinuous at symmetric inputs~\citep{dym2024equivariant}; what
matters is where the jump sits. We multiply each edge weight by $1+\epsilon r$, with
$r\sim\mathcal{U}[-1,1]$, which breaks every symmetry, and measure the relative change of the
fast-mode encoding (all eigenspaces). One tolerance $\tau$ governs every numerical decision:
eigenvalue grouping, class grouping and rank. Table~\ref{tab:perturb} gives the result for
$\tau=10^{-6}$ on 300 MOLTOX21 molecules with degenerate eigenspaces and on the 51 graphs of
SRG(29,14,6,7) and SRG(26,10,3,4). While $\epsilon<\tau$ the change is about $\epsilon$:
the encoding is Lipschitz there. Once $\epsilon$ exceeds $\tau$, degenerate eigenspaces split
and the encoding changes completely, as it must. With $\tau=10^{-8}$ and $10^{-4}$ the jump
moves with $\tau$ and the picture is otherwise the same. So $\tau$ states how much asymmetry
still counts as symmetry. For exact graphs, the default $10^{-6}$ is far from both rounding
error and real asymmetry.

\begin{table}[t]
\centering
\small
\caption{Relative change of the encoding under edge-weight noise $\epsilon$ ($\tau=10^{-6}$):
median, and share of graphs with a change above $10^{-2}$.}
\label{tab:perturb}
\begin{tabular}{lcccc}
\toprule
 & \multicolumn{2}{c}{MOLTOX21 (300)} & \multicolumn{2}{c}{SRG (51)}\\
$\epsilon$ & median & jumps & median & jumps\\
\midrule
$10^{-10}$ & $1.0\times10^{-10}$ & 0.3\% & $6.3\times10^{-11}$ & 0\%\\
$10^{-8}$ & $1.0\times10^{-8}$ & 1.0\% & $6.6\times10^{-9}$ & 0\%\\
$10^{-7}$ & $9.6\times10^{-8}$ & 2.3\% & $6.7\times10^{-8}$ & 0\%\\
$10^{-6}$ & $1.1\times10^{-6}$ & 22\% & $6.2\times10^{-7}$ & 10\%\\
$10^{-5}$ & 0.88 & 93\% & 1.59 & 96\%\\
$10^{-4}$ & 1.50 & 99\% & 1.68 & 100\%\\
\bottomrule
\end{tabular}
\end{table}

This test also exposed a convention shared with MAP and OAP: dropping one trivial eigenvector
is well defined only for connected graphs. With $c>1$ components, the trivial eigenvalue has
multiplicity $c$ and the dropped vector depends on the eigensolver's basis. Our code now drops
the whole trivial eigenspace; after this change no molecule jumps at $\epsilon=10^{-12}$.

\section{Conclusion and limitations}
Moment $n$-tuples characterize exactly which part of a Laplacian eigenspace can be
canonicalized: $\Fix(H_{\U})$ from the eigenvectors alone, and $\Fix(H^G_{\U})$ when the graph
is used. Our method reaches this bound in closed form and returns a certificate of what it
fixed. Existing canonicalizations claim a basis for 87--99\% of the eigenspaces where none
can exist, on strongly regular, CFI and molecular graphs alike. As a positional encoding,
MNC matches their downstream accuracy with exact invariance, is Lipschitz below its tolerance,
and tells where learning is still needed: randomizing only the unfixable part gave the best
mean on both datasets.

\paragraph{Limitations.}
\begin{itemize}
  \item Completeness is constructive but needs weights that separate orbits; on symmetric
        families low-order polynomial weights do not, and the needed order grows with the
        hardness of the graph.
  \item Using the graph changes what can be canonicalized (Corollary~\ref{cor:graph}). This is
        legitimate for graph learning, where the graph is always available, but comparisons
        with eigenvector-only methods should report both bounds, as we do.
  \item The method is discontinuous at symmetric inputs, as any canonicalization must
        be~\citep{dym2024equivariant}. The jump sits where the asymmetry reaches the
        tolerance $\tau$, and the encoding is Lipschitz below it (Table~\ref{tab:perturb}).
  \item Fast mode runs in polynomial time. Certified mode needs the orbits of $G_{\Pj}$ or
        $\Aut(G)$ for its target rank; computing them is exponential in the worst case, as
        for graph automorphism problems in general. It took at most 14\,s per molecule here,
        and standard tools such as nauty or Traces could replace our search.
  \item Certified mode relies on IR certificates reaching the orbit rank. They did on every
        eigenspace we tested, but this is not guaranteed in general; when they fall short,
        the output stays canonical and the shortfall is reported.
  \item With four seeds, the accuracy differences between canonicalizations are within noise
        (Section~\ref{sec:exp-gnn}).
\end{itemize}

\paragraph{Scope.}
We tested strongly regular and BREC graphs, 49 CFI graphs, all molecules of MOLTOX21 and
ZINC-12k, and downstream accuracy with GatedGCN on ZINC-12k and MOLTOX21 under the protocol
of \citet{ma2024canonicalization}.

\paragraph{Future work.}
Other positional-encoding architectures (BasisNet~\citep{lim2023sign},
PEG~\citep{wang2022peg}, SPE~\citep{huang2023stability}); larger datasets such as MOLPCBA;
joint canonicalization of all eigenspaces; weighted frames built from the singular values of
$\Xm$, which measure the distance to symmetry and could remove the jump; and the relation
between the order of the weights and the Weisfeiler--Leman hierarchy.

\section*{Acknowledgements}
The author used Claude (Anthropic) as a tool for polishing the writing and for assistance with coding.

\bibliographystyle{tmlr}
\bibliography{references}

\begin{thebibliography}{32}
\providecommand{\natexlab}[1]{#1}
\providecommand{\url}[1]{\texttt{#1}}
\expandafter\ifx\csname urlstyle\endcsname\relax
  \providecommand{\doi}[1]{doi: #1}\else
  \providecommand{\doi}{doi: \begingroup \urlstyle{rm}\Url}\fi

\bibitem[Babai et~al.(1982)Babai, Grigoryev, and Mount]{babai1982bounded}
L{\'a}szl{\'o} Babai, D.~Yu. Grigoryev, and David~M. Mount.
\newblock Isomorphism of graphs with bounded eigenvalue multiplicity.
\newblock In \emph{Proceedings of the 14th Annual ACM Symposium on Theory of
  Computing (STOC)}, pp.\  310--324, 1982.

\bibitem[Belkin \& Niyogi(2003)Belkin and Niyogi]{belkin2003laplacian}
Mikhail Belkin and Partha Niyogi.
\newblock Laplacian eigenmaps for dimensionality reduction and data
  representation.
\newblock \emph{Neural Computation}, 15\penalty0 (6):\penalty0 1373--1396,
  2003.

\bibitem[Bro et~al.(2008)Bro, Acar, and Kolda]{bro2008sign}
Rasmus Bro, Evrim Acar, and Tamara~G. Kolda.
\newblock Resolving the sign ambiguity in the singular value decomposition.
\newblock \emph{Journal of Chemometrics}, 22\penalty0 (2):\penalty0 135--140,
  2008.

\bibitem[Dwivedi et~al.(2020)Dwivedi, Joshi, Laurent, Bengio, and
  Bresson]{dwivedi2020benchmarking}
Vijay~Prakash Dwivedi, Chaitanya~K. Joshi, Thomas Laurent, Yoshua Bengio, and
  Xavier Bresson.
\newblock Benchmarking graph neural networks.
\newblock \emph{arXiv preprint arXiv:2003.00982}, 2020.

\bibitem[Dwivedi et~al.(2022)Dwivedi, Luu, Laurent, Bengio, and
  Bresson]{dwivedi2022lspe}
Vijay~Prakash Dwivedi, Anh~Tuan Luu, Thomas Laurent, Yoshua Bengio, and Xavier
  Bresson.
\newblock Graph neural networks with learnable structural and positional
  representations.
\newblock In \emph{International Conference on Learning Representations
  (ICLR)}, 2022.

\bibitem[Dym \& Gortler(2024)Dym and Gortler]{dym2024lowdim}
Nadav Dym and Steven~J. Gortler.
\newblock Low-dimensional invariant embeddings for universal geometric
  learning.
\newblock \emph{Foundations of Computational Mathematics}, pp.\  1--41, 2024.

\bibitem[Dym et~al.(2024)Dym, Lawrence, and Siegel]{dym2024equivariant}
Nadav Dym, Hannah Lawrence, and Jonathan~W. Siegel.
\newblock Equivariant frames and the impossibility of continuous
  canonicalization.
\newblock In \emph{International Conference on Machine Learning (ICML)}, volume
  235 of \emph{PMLR}, 2024.

\bibitem[Hordan et~al.(2024)Hordan, Amir, Gortler, and Dym]{hordan2024complete}
Snir Hordan, Tal Amir, Steven~J. Gortler, and Nadav Dym.
\newblock Complete neural networks for complete {E}uclidean graphs.
\newblock In \emph{Proceedings of the AAAI Conference on Artificial
  Intelligence}, volume~38, 2024.

\bibitem[Hordan et~al.(2025)Hordan, Bechler-Speicher, Lifshitz, and
  Dym]{hordan2025spectral}
Snir Hordan, Maya Bechler-Speicher, Gur Lifshitz, and Nadav Dym.
\newblock Spectral graph neural networks are incomplete on graphs with a simple
  spectrum.
\newblock In \emph{Advances in Neural Information Processing Systems
  (NeurIPS)}, 2025.

\bibitem[Hordan et~al.(2026)Hordan, Dym, and Seppelt]{hordan2026wl}
Snir Hordan, Nadav Dym, and Tim Seppelt.
\newblock Weisfeiler--Leman is incomplete on simple spectrum graphs, so
  canonicalize them.
\newblock In \emph{Advances in Neural Information Processing Systems
  (NeurIPS)}, 2026.
\newblock arXiv:2605.23446.

\bibitem[Hu et~al.(2020)Hu, Fey, Zitnik, Dong, Ren, Liu, Catasta, and
  Leskovec]{hu2020ogb}
Weihua Hu, Matthias Fey, Marinka Zitnik, Yuxiao Dong, Hongyu Ren, Bowen Liu,
  Michele Catasta, and Jure Leskovec.
\newblock Open graph benchmark: Datasets for machine learning on graphs.
\newblock \emph{arXiv preprint arXiv:2005.00687}, 2020.

\bibitem[Huang et~al.(2023)Huang, Lu, Robinson, Yang, Zhang, Jegelka, and
  Li]{huang2023stability}
Yinan Huang, William Lu, Joshua Robinson, Yu~Yang, Muhan Zhang, Stefanie
  Jegelka, and Pan Li.
\newblock On the stability of expressive positional encodings for graph neural
  networks.
\newblock \emph{arXiv preprint arXiv:2310.02579}, 2023.

\bibitem[Irwin et~al.(2012)Irwin, Sterling, Mysinger, Bolstad, and
  Coleman]{irwin2012zinc}
John~J. Irwin, Teague Sterling, Michael~M. Mysinger, Erin~S. Bolstad, and
  Ryan~G. Coleman.
\newblock {ZINC}: A free tool to discover chemistry for biology.
\newblock \emph{Journal of Chemical Information and Modeling}, 52\penalty0
  (7):\penalty0 1757--1768, 2012.

\bibitem[Kaba et~al.(2023)Kaba, Mondal, Zhang, Bengio, and
  Ravanbakhsh]{kaba2023equivariance}
S{\'e}kou-Oumar Kaba, Arnab~Kumar Mondal, Yan Zhang, Yoshua Bengio, and Siamak
  Ravanbakhsh.
\newblock Equivariance with learned canonicalization functions.
\newblock In \emph{International Conference on Machine Learning (ICML)}, 2023.

\bibitem[Kraft \& Procesi(1996)Kraft and Procesi]{kraft1996invariant}
Hanspeter Kraft and Claudio Procesi.
\newblock Classical invariant theory, a primer, 1996.
\newblock Lecture notes.

\bibitem[Kreuzer et~al.(2021)Kreuzer, Beaini, Hamilton, L{\'e}tourneau, and
  Tossou]{kreuzer2021san}
Devin Kreuzer, Dominique Beaini, William~L. Hamilton, Vincent L{\'e}tourneau,
  and Prudencio Tossou.
\newblock Rethinking graph transformers with spectral attention.
\newblock In \emph{Advances in Neural Information Processing Systems
  (NeurIPS)}, volume~34, 2021.

\bibitem[Lim et~al.(2023)Lim, Robinson, Zhao, Smidt, Sra, Maron, and
  Jegelka]{lim2023sign}
Derek Lim, Joshua Robinson, Lingxiao Zhao, Tess Smidt, Suvrit Sra, Haggai
  Maron, and Stefanie Jegelka.
\newblock Sign and basis invariant networks for spectral graph representation
  learning.
\newblock In \emph{International Conference on Learning Representations
  (ICLR)}, 2023.

\bibitem[Ma et~al.(2023)Ma, Wang, and Wang]{ma2023laplacian}
George Ma, Yifei Wang, and Yisen Wang.
\newblock Laplacian canonization: A minimalist approach to sign and basis
  invariant spectral embedding.
\newblock In \emph{Advances in Neural Information Processing Systems
  (NeurIPS)}, volume~36, 2023.

\bibitem[Ma et~al.(2024)Ma, Wang, Lim, Jegelka, and
  Wang]{ma2024canonicalization}
George Ma, Yifei Wang, Derek Lim, Stefanie Jegelka, and Yisen Wang.
\newblock A canonicalization perspective on invariant and equivariant learning.
\newblock In \emph{Advances in Neural Information Processing Systems
  (NeurIPS)}, 2024.

\bibitem[Maron et~al.(2019)Maron, Ben-Hamu, Shamir, and
  Lipman]{maron2019invariant}
Haggai Maron, Heli Ben-Hamu, Nadav Shamir, and Yaron Lipman.
\newblock Invariant and equivariant graph networks.
\newblock In \emph{International Conference on Learning Representations
  (ICLR)}, 2019.

\bibitem[Morris et~al.(2019)Morris, Ritzert, Fey, Hamilton, Lenssen, Rattan,
  and Grohe]{morris2019wl}
Christopher Morris, Martin Ritzert, Matthias Fey, William~L. Hamilton, Jan~Eric
  Lenssen, Gaurav Rattan, and Martin Grohe.
\newblock Weisfeiler and Leman go neural: Higher-order graph neural networks.
\newblock In \emph{AAAI Conference on Artificial Intelligence}, 2019.

\bibitem[Palais \& Terng(1987)Palais and Terng]{palais1987canonical}
Richard~S. Palais and Chuu-Lian Terng.
\newblock A general theory of canonical forms.
\newblock \emph{Transactions of the American Mathematical Society}, 1987.

\bibitem[Puny et~al.(2022)Puny, Atzmon, Ben-Hamu, Misra, Grover, Smith, and
  Lipman]{puny2022frame}
Omri Puny, Matan Atzmon, Heli Ben-Hamu, Ishan Misra, Aditya Grover, Edward~J.
  Smith, and Yaron Lipman.
\newblock Frame averaging for invariant and equivariant network design.
\newblock In \emph{International Conference on Learning Representations
  (ICLR)}, 2022.

\bibitem[Puny et~al.(2023)Puny, Lim, Kiani, Maron, and
  Lipman]{puny2023polynomials}
Omri Puny, Derek Lim, Bobak Kiani, Haggai Maron, and Yaron Lipman.
\newblock Equivariant polynomials for graph neural networks.
\newblock In \emph{International Conference on Machine Learning (ICML)}, 2023.

\bibitem[Ramp{\'a}{\v{s}}ek et~al.(2022)Ramp{\'a}{\v{s}}ek, Galkin, Dwivedi,
  Luu, Wolf, and Beaini]{rampasek2022gps}
Ladislav Ramp{\'a}{\v{s}}ek, Mikhail Galkin, Vijay~Prakash Dwivedi, Anh~Tuan
  Luu, Guy Wolf, and Dominique Beaini.
\newblock Recipe for a general, powerful, scalable graph transformer.
\newblock In \emph{Advances in Neural Information Processing Systems
  (NeurIPS)}, volume~35, 2022.

\bibitem[Tahri(2026)]{tahri2026ntuples}
Omar Tahri.
\newblock Global symmetry and orthogonal transformations from geometrical
  moment $n$-tuples.
\newblock \emph{arXiv preprint arXiv:2602.07736}, 2026.

\bibitem[Tahri \& Chaumette(2005)Tahri and Chaumette]{tahri2005point}
Omar Tahri and Fran{\c{c}}ois Chaumette.
\newblock Point-based and region-based image moments for visual servoing of
  planar objects.
\newblock \emph{IEEE Transactions on Robotics}, 21\penalty0 (6):\penalty0
  1116--1127, 2005.

\bibitem[Villar et~al.(2021)Villar, Hogg, Storey-Fisher, Yao, and
  Blum-Smith]{villar2021scalars}
Soledad Villar, David~W. Hogg, Kate Storey-Fisher, Weichi Yao, and Ben
  Blum-Smith.
\newblock Scalars are universal: Equivariant machine learning, structured like
  classical physics.
\newblock In \emph{Advances in Neural Information Processing Systems
  (NeurIPS)}, volume~34, 2021.

\bibitem[Wang et~al.(2022)Wang, Yin, Zhang, and Li]{wang2022peg}
Haorui Wang, Haoteng Yin, Muhan Zhang, and Pan Li.
\newblock Equivariant and stable positional encoding for more powerful graph
  neural networks.
\newblock In \emph{International Conference on Learning Representations
  (ICLR)}, 2022.

\bibitem[Wang \& Zhang(2024)Wang and Zhang]{wang2024brec}
Yanbo Wang and Muhan Zhang.
\newblock An empirical study of realized {GNN} expressiveness.
\newblock In \emph{International Conference on Machine Learning (ICML)}, 2024.
\newblock BREC dataset; arXiv:2304.07702.

\bibitem[Xu et~al.(2019)Xu, Hu, Leskovec, and Jegelka]{xu2019gin}
Keyulu Xu, Weihua Hu, Jure Leskovec, and Stefanie Jegelka.
\newblock How powerful are graph neural networks?
\newblock In \emph{International Conference on Learning Representations
  (ICLR)}, 2019.

\bibitem[Zaheer et~al.(2017)Zaheer, Kottur, Ravanbakhsh, Poczos, Salakhutdinov,
  and Smola]{zaheer2017deepsets}
Manzil Zaheer, Satwik Kottur, Siamak Ravanbakhsh, Barnabas Poczos, Russ~R.
  Salakhutdinov, and Alexander~J. Smola.
\newblock Deep sets.
\newblock In \emph{Advances in Neural Information Processing Systems
  (NeurIPS)}, 2017.

\end{thebibliography}
\appendix
\section{Proofs of Section~\ref{sec:ntuples}}
\label{app:proofs}
\begin{proof}[Proof of Lemma~\ref{lem:dmoment}]
Differentiate $\sum_a(e^{t\G}\uu_a)^{\bm\alpha}$ at $t=0$: the product rule gives
$\sum_a\sum_i\alpha_i\,\uu_a^{\bm\alpha-\mathbf e_i}\sum_jg_{ij}u_{aj}$.
\end{proof}

\begin{proof}[Proof of Theorem~\ref{thm:system}]
($\Rightarrow$) Differentiate $\A\rho_{\vv}(e^{t\G_k})=e^{t\G_k}\A$ at $t=0$.
($\Leftarrow$) The set of $\G\in\so$ with $\A\,d\rho_{\vv}(\G)=\G\A$ is a linear subspace,
and it is closed under brackets because $d\rho_{\vv}$ is a Lie-algebra homomorphism:
$\A[d\rho_{\vv}(\G),d\rho_{\vv}(\mathbf H)]=[\G,\mathbf H]\A$. So it is all of $\so$.
For $\G\in\so$, $\bm\Phi(t)=e^{-t\G}\A\rho_{\vv}(e^{t\G})$ has
$\bm\Phi'(t)=e^{-t\G}(\A\,d\rho_{\vv}(\G)-\G\A)\rho_{\vv}(e^{t\G})=0$, so
$\A\rho_{\vv}(e^{\G})=e^{\G}\A$. The exponential map is onto the compact connected group
$\mathrm{SO}(d)$. The Kronecker form uses $\vecop(\A\Lambda)=(\Lambda\T\otimes\Id)\vecop(\A)$.
\end{proof}

\begin{proof}[Proof of Proposition~\ref{prop:parity}]
(i) For even $d$, $-\Id\in\mathrm{SO}(d)$, so $-\A=\A\rho_{\vv}(-\Id)=(-1)^{\deg\vv}\A$.
(ii)--(iii) For odd $d$ and improper $\mathbf g$, $-\mathbf g\in\mathrm{SO}(d)$ and
$\A\rho_{\vv}(\mathbf g)=(-1)^{\deg\vv}\A\rho_{\vv}(-\mathbf g)=(-1)^{\deg\vv+1}\mathbf g\A$.
\end{proof}

\begin{proof}[Proof of Proposition~\ref{prop:ident}]
If $\mathbf g_1\Xm=\mathbf g_2\Xm$, then $\mathbf h=\mathbf g_2\T\mathbf g_1$ fixes the
column space $W$ of $\Xm$. If $\dim W=d$, $\mathbf h=\Id$. If $\dim W<d$, a reflection of
$W^\perp$ is a second solution. The Procrustes formula is classical.
\end{proof}

\begin{proof}[Proof of Lemma~\ref{lem:reduction}]
($\Leftarrow$) $\U\T\w(\Pj)$ is polynomial in $\U$; it is $\Od$-equivariant because $\Pj$ is
invariant and $(\U\Q)\T=\Q\T\U\T$; it is permutation invariant because
$(\Pp\U)\T\w(\Pp\Pj\Pp\T)=\U\T\Pp\T\Pp\w(\Pj)$.
($\Rightarrow$) By the first fundamental theorem of invariant theory for $\Od$ in its
vector-valued form~\citep{kraft1996invariant,villar2021scalars}, an $\Od$-equivariant
polynomial map of $n$ vectors is $\sum_a g_a\uu_a$ with $g_a$ polynomials in the inner products
$\uu_b\T\uu_c=P_{bc}$. Set $\w=(g_a)_a$, so $\x(\U)=\U\T\w(\Pj)$.
Its average $\bar\w(\Pj)=\frac1{n!}\sum_{\sigma}\Pp_\sigma\T\w(\Pp_\sigma\Pj\Pp_\sigma\T)$
is equivariant, and permutation invariance of $\x$ gives
\[
\x(\U)=\tfrac1{n!}\textstyle\sum_\sigma\x(\Pp_\sigma\U)
=\tfrac1{n!}\sum_\sigma\U\T\Pp_\sigma\T\w(\Pp_\sigma\Pj\Pp_\sigma\T)=\U\T\bar\w(\Pj).
\qedhere
\]
\end{proof}

\section{CFI graphs}
\label{sec:exp-cfi}
CFI graphs~\citep{wang2024brec} are built to defeat Weisfeiler--Leman tests. We ran the first
60 (30 pairs, $n=18$ to $118$) with a limit of 120\,s per graph for the ground truth; 49
completed. They have 519 eigenspaces with $d\ge2$ (106 with $d\ge4$, up to $d=50$).
All are symmetric and none is canonicalizable: of 1{,}702 dimensions, only 17 can be fixed
from $\U$ and 22 using the graph. MAP, FA-lap and OAP nevertheless return a full basis on
453, 513 and 474 of the 519. MNC makes no false claim; fast mode is exact on 514 and
certified mode on all 519, in 0.14\,s per graph (median, excluding the orbit search).

\end{document}